\documentclass[letterpaper]{article} 
\usepackage[preprint]{aaai2027}

\usepackage[hyphens]{url} 
\usepackage{graphicx} 
\usepackage{natbib} 
\usepackage{booktabs}
\usepackage{amsmath}
\usepackage{amssymb}
\usepackage{bm}

\graphicspath{{figures/}}

\title{RoVLA: Hierarchical Ground-and-Align Post-Training for Video-Pretrained VLAs}
\author{
    Shuaiyang Xie\textsuperscript{\rm 1},
    He Guan\textsuperscript{\rm 2},
    Gaoteng Liu\textsuperscript{\rm 3},
    Yuxi Wang\textsuperscript{\rm 1}\corresponding,
    Junyu Dong\textsuperscript{\rm 1}
}

\affiliations{
    \textsuperscript{\rm 1}Ocean University of China,\quad
    \textsuperscript{\rm 2}five-ages,\quad
    \textsuperscript{\rm 3}Jilin University\\
    \texttt{shuaiyangxie@stu.ouc.edu.cn},\quad
    \texttt{yuxiwang93@gmail.com}
}

\begin{document}

\maketitle

\begin{abstract}
Vision-Language-Action (VLA) models have achieved impressive manipulation performance, yet they rely heavily on costly action-labeled robot trajectories. In contrast, large-scale human and robot videos provide abundant semantic, motion, and interaction knowledge, offering a scalable alternative for policy learning. However, adapting a video-pretrained foundation to a target robot remains challenging, as its broad semantic, motion, and interaction priors must be effectively transferred to robot control while being grounded in the target embodiment-specific perception and continuous action space using only limited demonstrations, and the resulting policy must remain consistent during closed-loop execution. In this paper, we present \textbf{RoVLA}, a hierarchical Ground-and-Align post-training framework that organizes target-robot adaptation into two functionally dependent stages. Specifically, \emph{Embodied Grounding} bridges the foundation-to-control gap by jointly optimizing broad robot trajectories and limited target demonstrations under domain-randomized observations, grounding the video priors in the target action space while retaining broad robot--action supervision. \emph{Flow Preference Alignment} subsequently refines the grounded policy to address the closed-loop consistency gap through offline preference optimization in continuous flow space, selecting expert-consistent stochastic flow hypotheses under identical expert supervision and constraining policy updates with a grounded reference policy. The entire procedure is fully offline and requires no external task rewards, learned critics, human preferences, or additional robot interaction. RoVLA achieves 93.8\% success on LIBERO-10 and demonstrates strong performance across four real-world tasks using 50 demonstrations per task.
\end{abstract}

\section{Introduction}
\label{sec:intro}
\begin{figure}[!t]
  \centering
  \includegraphics[width=0.98\linewidth]{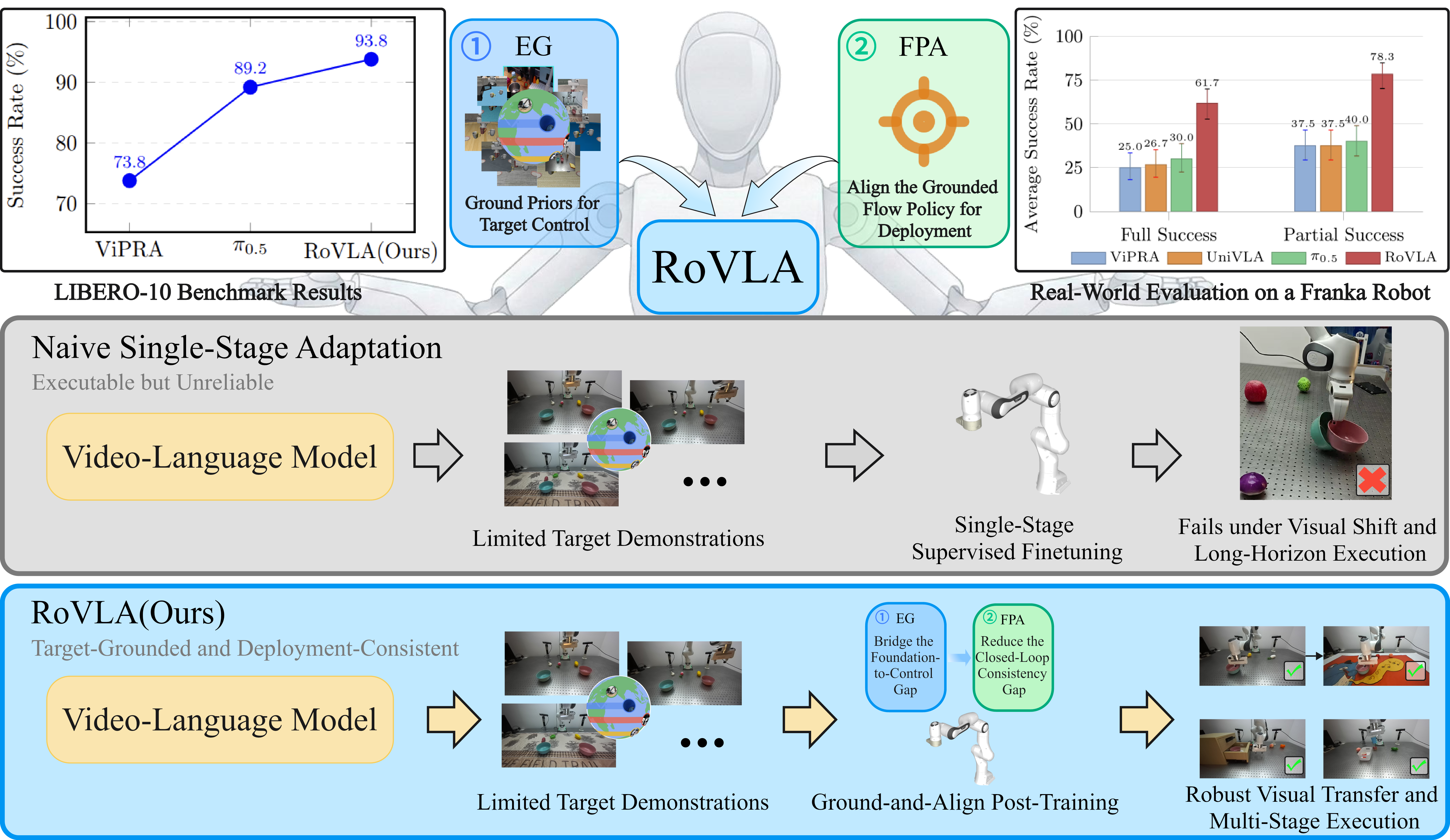}
\caption{\textbf{Motivation and overview of RoVLA.}
Naive single-stage finetuning on limited target demonstrations may overfit to narrow visual conditions and yield unreliable long-horizon execution. RoVLA addresses these challenges through hierarchical Ground-and-Align post-training: EG grounds inherited video priors in the target embodiment and action space, while FPA refines the grounded policy for consistent closed-loop deployment.}
\label{fig:teaser}
\end{figure}

Vision-Language-Action (VLA) models integrate visual perception, language understanding, and action generation within a unified policy for general-purpose robot control~\cite{brohan2022rt1,driess2023palme,zitkovich2023rt2}. Scaling action-labeled robot trajectories across tasks and embodiments has produced increasingly capable policies for language-conditioned manipulation, dexterous control, and long-horizon task execution~\cite{oxe2023openx,ghosh2024octo,kim24openvla,black2024pi0,black2025pi05,zhang2026atomicvla}. However, collecting diverse robot demonstrations remains prohibitively expensive, limiting further scaling. In contrast, internet-scale human and robot videos provide abundant semantic, motion, and interaction knowledge without requiring action annotations. Motivated by this opportunity, recent works pretrain VLA foundations on large-scale videos before adapting them to downstream robots with limited action-labeled data~\cite{ye2024lapa,bu2025univla,routray2025vipra,chen2025moto,yang2026como}. Despite their promising performance, efficiently converting a video-pretrained foundation model into a reliable robot controller using limited demonstrations remains an open challenge: adaptation must establish embodiment-specific observation--action semantics without collapsing the broad pretrained priors, and the resulting policy must execute consistently in closed loop. As previewed in Fig.~\ref{fig:teaser}, these requirements define two sequentially dependent adaptation gaps and motivate the ordered Ground-and-Align strategy used by RoVLA.

The difficulty stems from two fundamentally different adaptation problems. The first is the \emph{foundation-to-control gap}. Video pretraining equips the model with rich semantic understanding, motion priors, and interaction knowledge, but these representations are not grounded in the observation distribution, embodiment, or continuous action space of the target robot. Limited demonstrations provide the missing correspondence between perception and action, yet cover only a narrow range of visual conditions and behaviors. Consequently, naive finetuning often establishes executable action mappings at the cost of overfitting to the target demonstrations, reducing broad visual and behavioral coverage~\cite{li2026vlageneralization}. The second challenge is the \emph{closed-loop consistency gap}. Even after embodiment grounding, behavior cloning supervises only expert-visited states~\cite{osa2018imitation,ross2011dagger}, while history-agnostic VLAs may overlook execution context required under partial observability~\cite{xiao2026avavla}. Conventional flow matching averages supervision over sampled flow states without exploiting their relative expert-flow agreement within the same example. During deployment, small deviations in one action chunk alter subsequent observations, causing compounding errors over long horizons. Unlike the foundation-to-control gap, this challenge concerns improving the consistency of an already grounded policy during closed-loop execution rather than learning target action semantics.

Existing methods do not explicitly respect this dependency. Supervised finetuning commonly optimizes target grounding and policy refinement within one objective, and limited data may narrow the visual and behavioral support inherited from pretraining~\cite{ye2024lapa,bu2025univla,routray2025vipra,chen2025moto,yang2026como}. Reinforcement-learning-based post-training instead uses task rewards, learned values, or environment interaction~\cite{chen2026pirl,lyu2025fpo}, while test-time refinement selects stochastic flow candidates with an additional value estimator~\cite{song2026fmsteer}. These approaches either couple grounding and refinement or introduce additional online signals or deployment-time modules. We argue that the two objectives should be organized hierarchically because reliable policy alignment becomes meaningful only after the video-pretrained foundation has acquired target-specific observation and action semantics.

In this paper, we propose \textbf{RoVLA}, a hierarchical Ground-and-Align post-training framework that adapts a motion-aware video--language foundation to continuous target-robot control using limited demonstrations. RoVLA organizes this adaptation into two functionally dependent stages. \emph{Embodied Grounding} (EG) bridges the foundation-to-control gap by jointly optimizing broad robot trajectories and limited target demonstrations under domain-randomized observations, grounding the video priors in the target action space. Building on the grounded policy, \emph{Flow Preference Alignment} (FPA) addresses the closed-loop consistency gap through offline preference optimization in continuous flow space, selecting expert-consistent stochastic flow hypotheses generated under identical expert supervision and constraining policy updates. The entire procedure is fully offline and requires no external task rewards, learned critics, human preferences, or additional robot interaction.

Our key contributions are summarized below.
\begin{itemize}
    \item We propose a hierarchical Ground-and-Align framework that explicitly separates target-robot grounding from the subsequent refinement of the grounded policy.
    \item We introduce Embodied Grounding to retain supervision from diverse robot trajectories, and Flow Preference Alignment to perform critic-free, reference-constrained relative alignment of stochastic flow hypotheses during policy refinement.
    \item We achieve the highest LIBERO-10 success rate among the results reported in Table~\ref{tab:sim_results} and substantial gains on four real-world tasks using 50 target demonstrations per task and a single third-person camera.
\end{itemize}

\begin{figure*}[t]
\centering
\includegraphics[width=\textwidth]{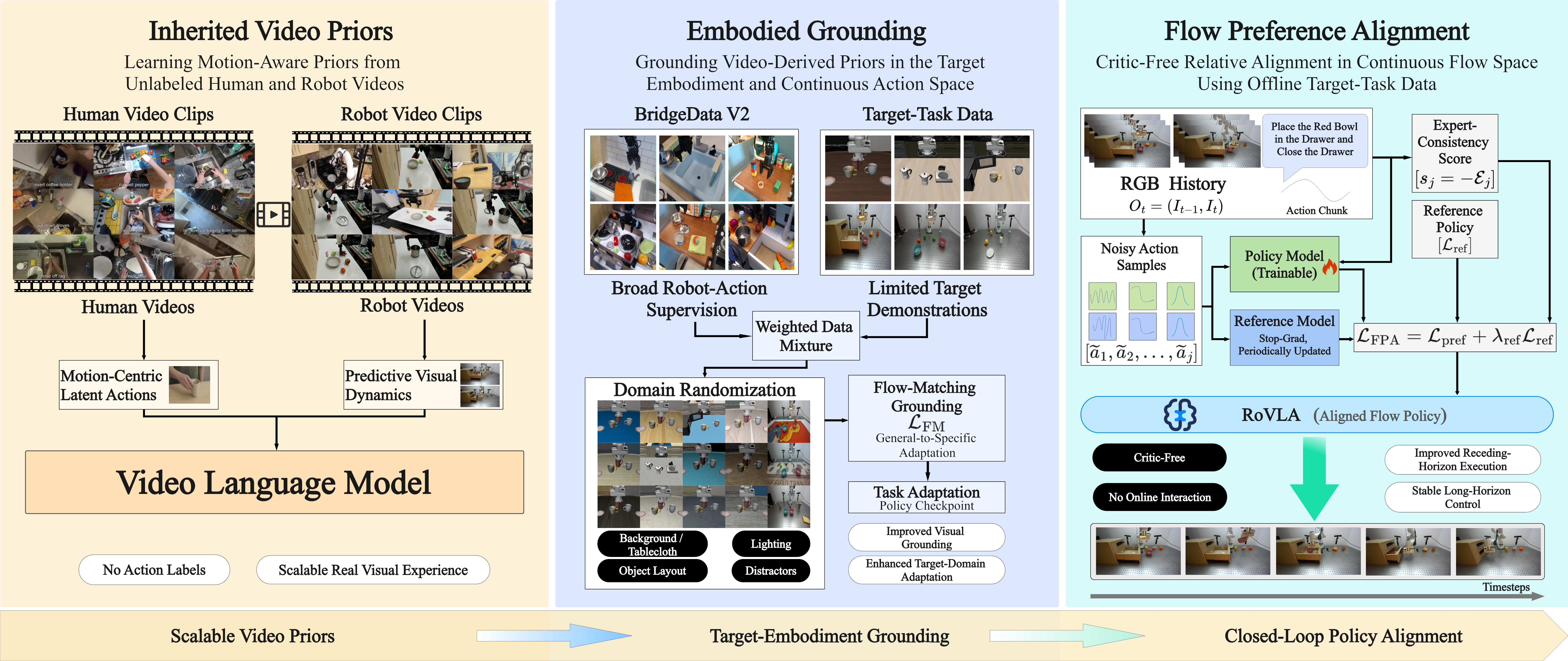}
\caption{\textbf{RoVLA framework.} RoVLA builds on a motion-aware video--language foundation pretrained on unlabeled human and robot videos, and adapts it through two ordered post-training stages. (1) \textbf{Embodied Grounding} combines broad robot trajectories with limited target demonstrations under domain-randomized observations to obtain a target-grounded flow policy. (2) \textbf{Flow Preference Alignment} selectively optimizes stochastic flow hypotheses according to their relative expert consistency while constraining policy updates with a reference policy, producing the final aligned policy for closed-loop control.}
\label{fig:framework}
\end{figure*}

\section{Related Works}
\label{sec:related}
\textbf{Video-Pretrained Vision-Language-Action Models.}
Recent VLAs map multimodal inputs to robot control through discrete action tokens or continuous diffusion and flow decoders~\cite{kim24openvla,black2024pi0,black2025pi05,ghosh2024octo}. Large-scale video supervision provides transferable visual features~\cite{nair2023r3m,xiao2022mvp}, action-free motion abstractions~\cite{ye2024lapa,collins2025amplify}, and priors for continuous control~\cite{bu2025univla,routray2025vipra}. Video-to-action transfer has been modeled using web-video interaction tracks~\cite{bharadhwaj2024track2act}, latent motion tokens~\cite{chen2025moto}, and pseudo actions derived from continuous latent motion~\cite{yang2026como}. Other approaches jointly predict visual states and actions or leverage visual foresight to guide policies~\cite{ma2026vita,liang2026mmact,zhang2026foreact,pai2025mimicvideo,liang2025videopolicy,chen2025largevideoplanner}. Rather than introducing a new video-pretraining objective, RoVLA studies how video-derived semantic, motion, and interaction priors can be effectively grounded and aligned for reliable target-robot control.

\textbf{Target-Embodiment Grounding with Limited Demonstrations.}
Target-only imitation learning calibrates downstream observations and action coordinates, but limited demonstrations cover few scenes and expert states~\cite{osa2018imitation,mandlekar2022whatmatters,zhao2023act,chi2023diffusionpolicy}. Cross-domain few-shot learning has also highlighted the importance of effective knowledge transfer under limited target-domain supervision~\cite{wang2023informative,wang2023mmt}. Viewpoint and visual-perturbation failures have also been linked to misaligned spatial representations during VLA adaptation~\cite{li2026vlageneralization}. Large robot datasets provide varied action semantics but cannot alone specify a new target camera, embodiment, or control distribution~\cite{walke2023bridgedatav2,oxe2023openx,ghosh2024octo,black2025pi05}. Domain randomization varies visual conditions~\cite{tobin2017domainrand,sadeghi2017cad2rl,james2019rcan}, but supplies no action grounding. Controllable scene generation offers complementary means of constructing diverse visual environments~\cite{zhou2025scenex}. Our Embodied Grounding stage combines these complementary sources. Broad trajectories retain diverse robot-action supervision, limited target demonstrations establish embodiment-specific observation and action conventions, and domain-randomized observations discourage dependence on the target dataset's narrow visual conditions.

\textbf{Policy Alignment for Continuous Robot Control.}
Behavior cloning fits expert actions at demonstrated states but does not optimize the state distribution induced at deployment~\cite{osa2018imitation,ross2011dagger}. Recurrent visual-state modeling instead retains execution history~\cite{xiao2026avavla}. Offline RL improves fixed-data policies through value learning, policy constraints, or return-conditioned objectives~\cite{fujimoto2019bcq,kumar2020cql,kostrikov2022iql,chen2021decisiontransformer}, and recent reinforcement finetuning applies policy optimization to flow-based VLAs~\cite{chen2026pirl,lyu2025fpo}. FM-Steer samples flow candidates at test time and selects them with a value estimator~\cite{song2026fmsteer}. RoVLA instead ranks within-sample stochastic flow hypotheses by agreement with the corresponding expert flow, without human feedback or environment returns. FPA is fully offline and critic-free, with no deployment-time module.

\section{Method}
\label{sec:method}

\subsection{Overview and Problem Formulation}

RoVLA adapts a video-pretrained vision--language foundation to reliable target-robot control using limited demonstrations. Given a two-frame history of third-person RGB observations
$o_t=\{I_{t-1},I_t\}$ and a language instruction $l$, the policy
generates a continuous action chunk
\begin{equation}
\hat{\mathbf a}_t=
[\hat{\mathbf a}_{t,1},\ldots,\hat{\mathbf a}_{t,H}]^\top
\in\mathbb R^{H\times d_a}.
\end{equation}
where $H=14$ and $d_a=7$ denote the action horizon and the dimensionality of 7D delta end-effector control, respectively. During deployment, the robot executes a prefix of the predicted chunk and replans from updated observations, enabling receding-horizon closed-loop control.

As illustrated in Fig.~\ref{fig:framework}, RoVLA follows a two-stage Ground-and-Align post-training framework. Embodied Grounding (EG) combines broad robot trajectories with limited target demonstrations and domain-randomized observations to ground the inherited video priors in the target observation and action spaces. Flow Preference Alignment (FPA) then refines the grounded flow policy through relative expert-flow consistency and reference-constrained alignment, producing the final policy for deployment.

\subsection{Embodied Grounding}
\label{sec:embodied_grounding}

We adapt the inherited video--language foundation to the target robot. Although video pretraining provides transferable semantic and motion priors, they are not grounded in the target camera distribution, embodiment, or continuous action space. Limited target demonstrations provide the required observation--action correspondence but span only a narrow range of visual conditions and robot states, limiting effective transfer of the pretrained priors to robot control. Embodied Grounding (EG) addresses this foundation-to-control gap by jointly training on broad robot trajectories and limited target demonstrations, with domain randomization applied to target observations during training.

\begin{figure}[t]
    \centering
    \includegraphics[width=\linewidth]{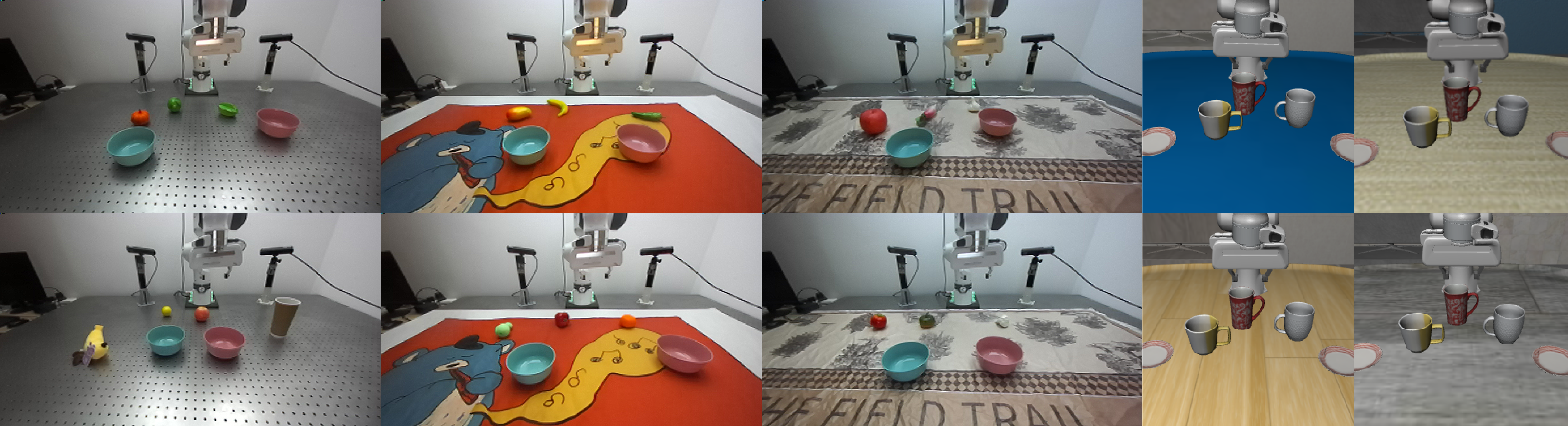}
    \caption{Examples of domain-randomized target observations used during EG. Appearance factors and non-interacting scene elements are varied while preserving the demonstrated robot--object interaction and action labels.}
    \label{fig:dr_example}
\end{figure}

We use BridgeData V2~\cite{walke2023bridgedatav2} as the broad robot dataset. Each minibatch contains equal numbers of broad- and target-robot samples, with target samples drawn with replacement. Broad trajectories preserve diverse robot--action supervision, while target demonstrations specify the target camera, embodiment, language instructions, and continuous action convention. To avoid overly narrow visual support, we apply domain randomization only to target observations during training. The randomization covers illumination, background appearance, table and workspace textures, task-valid object layouts, distractors, and other non-interacting scene elements. Multiple appearance and layout perturbations can be composed within one observation, exposing the policy to configurations absent from the original demonstrations. Importantly, target object identities, task semantics, robot--object interactions, and expert action labels are preserved, retaining the same control supervision while varying task-irrelevant visual factors. Broad-robot observations remain unmodified, and domain randomization is disabled at deployment. Representative examples are shown in Fig.~\ref{fig:dr_example}.

EG optimizes the inherited flow-matching action decoder on the balanced mixed data. Let
$\mathbf a_t^\star\in\mathbb R^{H\times d_a}$ denote the expert action chunk,
let $f_\theta$ predict the action-space velocity, and let
$\boldsymbol\epsilon\sim\mathcal N(0,I)$ denote Gaussian action noise. With
$\sigma_{\min}=0.001$, we sample $z\sim\mathrm{Beta}(1.5,1)$ and construct
the intermediate action chunk and target velocity as
\begin{equation}
\begin{aligned}
u &= (1-\sigma_{\min})(1-z),\\
\tilde{\mathbf a}_u
&=\bigl[1-(1-\sigma_{\min})u\bigr]\boldsymbol\epsilon
+u\mathbf a_t^\star,\\
\mathbf v^\star
&=\mathbf a_t^\star-(1-\sigma_{\min})\boldsymbol\epsilon.
\end{aligned}
\label{eq:eg_flow_path}
\end{equation}
The grounded flow-matching objective is
\begin{equation}
\mathcal L_{\mathrm{EG}}
=
\frac{
\sum_{i=1}^{H}m_i
\left\|
f_\theta(\tilde{\mathbf a}_u,u\mid o_t,l)_i
-\mathbf v_i^\star
\right\|_2^2
}{
d_a\sum_{i=1}^{H}m_i
}.
\label{eq:eg_training}
\end{equation}
For target samples, domain randomization is applied to the observation history before it is passed to the policy, whereas broad-robot samples use their recorded observations. The mask $m_i$ excludes padded action steps, and $d_a$ averages the loss across action dimensions. Starting from the inherited parameters $\theta_0$, EG produces the target-grounded policy $f_{\theta_{\mathrm{EG}}}$, which initializes the subsequent alignment stage.

\subsection{Flow Preference Alignment}
\label{sec:method_align}

After establishing target-robot grounding, we refine the policy for consistent closed-loop execution. Standard flow matching assigns equal weight to all sampled flow states without distinguishing their expert-flow agreement. Consequently, unreliable predictions with large expert-flow errors contribute equally to training, potentially diluting informative supervision and reducing action-generation consistency. Even within the same expert-labeled example, different noise and flow-time samples can yield predictions with substantially different expert-flow agreement. Flow Preference Alignment (FPA) exploits this within-sample variation as a relative offline alignment signal, requiring only target demonstrations and no task rewards, learned critics, or additional robot interaction.

FPA initializes a trainable flow policy $f_\theta$ and a no-gradient reference policy $f_{\mathrm{ref}}$ from the grounded EG checkpoint. For each target sample, we construct $G=4$ stochastic flow hypotheses sharing the same observation, instruction, expert action chunk, and validity mask. Each hypothesis samples a flow time $u_j\sim\mathcal U(0,1)$ and Gaussian action noise $\boldsymbol\epsilon_j\sim\mathcal N(0,I)$:

\begin{equation}
\begin{aligned}
\tilde{\mathbf a}_j
&=
\bigl[1-(1-\sigma_{\min})u_j\bigr]\boldsymbol\epsilon_j
+u_j\mathbf a_t^\star,\\
\mathbf v_j^\star
&=
\mathbf a_t^\star-(1-\sigma_{\min})\boldsymbol\epsilon_j,\\
\hat{\mathbf v}_j
&=
f_\theta(\tilde{\mathbf a}_j,u_j\mid o_t,l).
\end{aligned}
\label{eq:fpa_hypotheses}
\end{equation}
Because all hypotheses share the same expert supervision and differ only in their sampled flow states and model stochasticity, their relative agreement with the expert flow can be compared within each group.

We measure each hypothesis using its masked expert-flow error $\mathcal E_j$ and define its consistency score as $s_j=-\mathcal E_j$:
\begin{equation}
\begin{aligned}
\mathcal E_j
&=
\frac{
\sum_{i=1}^{H}m_i
\left\|
\hat{\mathbf v}_{j,i}
-\mathbf v_{j,i}^\star
\right\|_2^2
}{
\sum_{i=1}^{H}m_i+\delta_m
},\\
s_j&=-\mathcal E_j,
\qquad
\mu_s=\frac{1}{G}\sum_{j=1}^{G}s_j,\\
\mathcal L_{\mathrm{pref}}
&=
\frac{1}{G}\sum_{j=1}^{G}
\mathcal E_j\,
\operatorname{sg}
\left[
\mathbf 1(s_j>\mu_s)
\right],
\end{aligned}
\label{eq:fpa_scoring}
\end{equation}
where $\delta_m$ is a small stabilizing constant and $\operatorname{sg}$ denotes stop-gradient. The resulting objective selectively optimizes hypotheses whose predicted flows are more expert-consistent than the within-sample average.

Selective optimization alone may cause the policy to drift from the target grounding established by EG. We therefore constrain the trainable predictions using the reference policy evaluated on the same noisy flow states:
\begin{equation}
\begin{aligned}
\hat{\mathbf v}^{\mathrm{ref}}_j
&=
f_{\mathrm{ref}}(\tilde{\mathbf a}_j,u_j\mid o_t,l),\\
\mathcal L_{\mathrm{ref}}
&=
\frac{1}{GH}
\sum_{j=1}^{G}\sum_{i=1}^{H}
m_i
\left\|
\hat{\mathbf v}_{j,i}
-\hat{\mathbf v}^{\mathrm{ref}}_{j,i}
\right\|_2^2,\\
\mathcal L_{\mathrm{FPA}}
&=
\mathcal L_{\mathrm{pref}}
+\lambda_{\mathrm{ref}}\mathcal L_{\mathrm{ref}}.
\end{aligned}
\label{eq:fpa_alignment}
\end{equation}
The preference term emphasizes relatively expert-consistent flow hypotheses, while the reference term limits excessive deviation from the grounded policy. The reference policy receives no gradient and is periodically updated from the trainable policy, providing a proximal constraint throughout the alignment stage.

After training, FPA retains only the aligned policy $f_{\theta_{\mathrm{FPA}}}$. The reference branch and consistency scoring are discarded, introducing no additional deployment-time module.

\section{Experiments}

We conduct experiments in simulation and on a physical robot to address three questions:
(i) Does Ground-and-Align post-training improve target-robot manipulation over video-pretrained and general-purpose VLA baselines?
(ii) Does RoVLA remain effective under visual variation and multi-stage execution?
(iii) What are the individual and combined contributions of EG and FPA?

\subsection{Evaluation Setup}
\label{sec:exp_data}

\paragraph{Simulation Benchmarks.}
We evaluate RoVLA on LIBERO-10~\cite{liu2023libero}, which contains ten long-horizon, language-conditioned manipulation tasks with diverse object interactions and multi-stage goals. Following the standard protocol, we evaluate each task over ten trials and five seeds, totaling 500 episodes, and report the average success rate.

\begin{figure}[t]
    \centering
    \includegraphics[width=\linewidth]{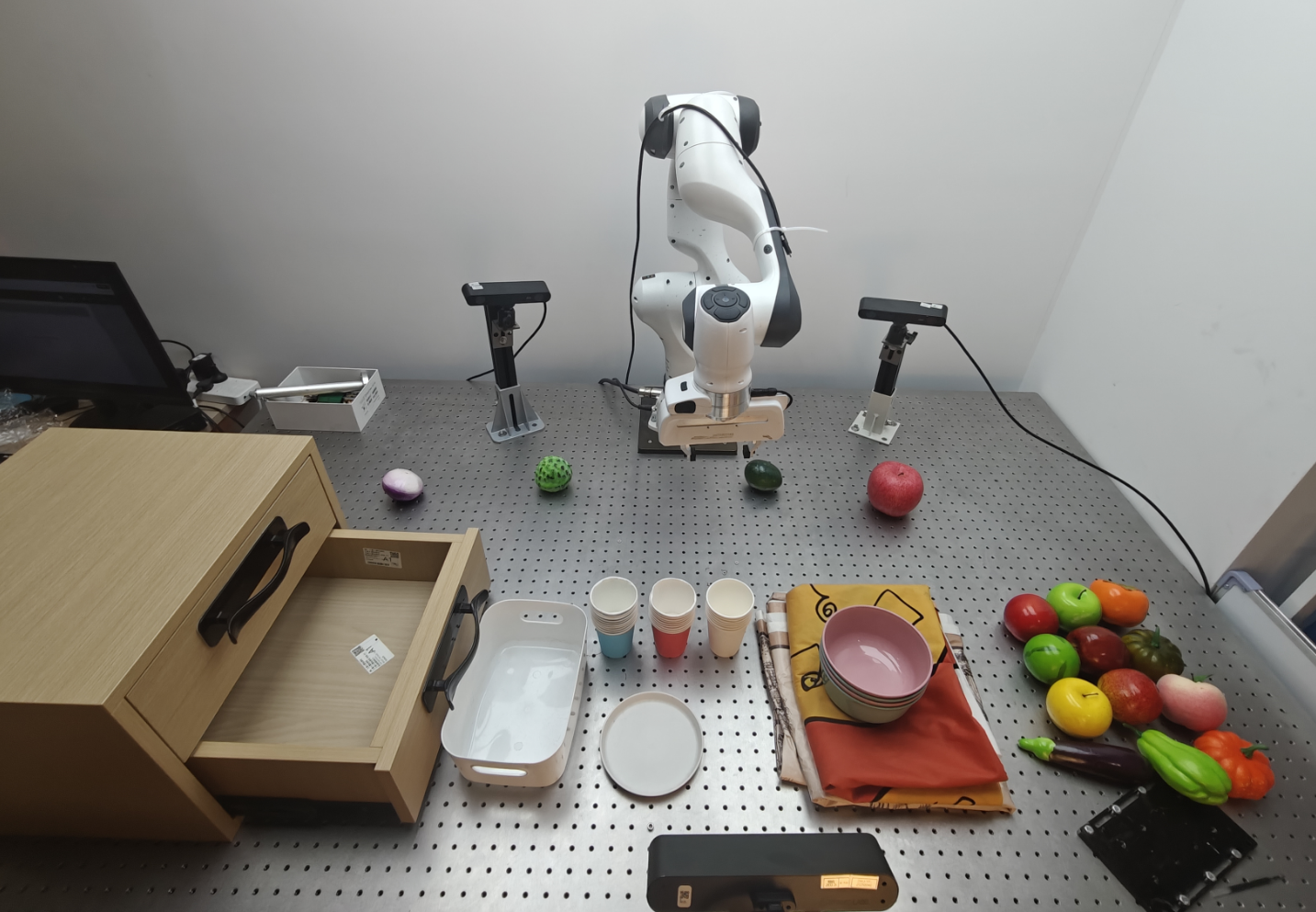}
    \caption{Real-world robot setup, third-person RGB view, and task objects.}
    \label{fig:real_setup}
\end{figure}

\paragraph{Real-World Manipulation.}
We further evaluate RoVLA on a Franka Emika Panda using only a fixed third-person RGB camera and language instructions. As shown in Fig.~\ref{fig:real_setup}, the evaluation contains four tasks:
(1) \textbf{Mug-to-plate}: place a small white mug on a narrow plate;
(2) \textbf{Dual-mug basket}: sequentially place a red mug and a blue mug into a basket;
(3) \textbf{Bowl stacking}: stack a red bowl on a green bowl under variations in lighting, background, table surface, object layout, and distractors; and
(4) \textbf{Drawer + close}: place a red bowl in a drawer and close it.
These tasks cover fine-grained placement, visual variation, sequential object transfer, and multi-stage manipulation. Each task contains 50 teleoperated demonstrations with randomized object placements.

\paragraph{Real-World Protocol and Metrics.}
Each method is evaluated over 30 trials per task, totaling 120 trials. Lighting, object initialization, and distractor variations follow the same predefined schedules for all methods. We report two complementary metrics:
\textbf{full success}, which requires completing the entire instruction, and
\textbf{cumulative partial success}, which requires reaching at least one predefined intermediate subgoal and includes full-success trials.
The partial subgoals are lifting the mug, placing one of the two mugs, grasping the target bowl, and inserting the bowl without closing the drawer, respectively. We report two-sided 95\% Wilson score confidence intervals for aggregate results.

\subsection{Baselines}
\label{sec:baselines}

\paragraph{General-Purpose VLA Baselines.}
We compare RoVLA with OpenVLA~\cite{kim24openvla}, 
$\pi_{0}$-FAST and $\pi_{0}$~\cite{black2024pi0}, 
$\pi_{0.5}$~\cite{black2025pi05}, and 
PALM~\cite{liu2026palm}, covering discrete-token, diffusion-based, 
and continuous flow-based action models. In both simulation and 
real-world evaluations, we report two $\pi_{0.5}$ configurations: 
$\pi_{0.5}$ (RGB--language), which uses the same third-person RGB 
observations and language instructions as RoVLA, and 
$\pi_{0.5}$ (full inputs), which follows its official observation 
configuration. These two settings provide an input-matched comparison 
and a complementary evaluation under the original model configuration.

\paragraph{Video-Pretrained and Latent-Action Baselines.}
We additionally compare with UniVLA~\cite{bu2025univla} and 
ViPRA~\cite{routray2025vipra}, which leverage video-derived or 
latent-action priors for robot control. ViPRA and RoVLA share the 
same video-pretrained VLM backbone, while RoVLA further applies the 
proposed Ground-and-Align post-training framework. Under the 
input-matched setting, ViPRA, UniVLA, $\pi_{0.5}$ (RGB--language), 
and RoVLA use the same third-person RGB observations, language 
instructions, continuous action representation, and evaluation protocol.

\subsection{Main Results}

\paragraph{Simulation Results.}
\label{sec:exp_sim}

Table~\ref{tab:sim_results} reports the average success rates on LIBERO-10. RoVLA achieves the best overall performance among the compared methods, reaching 93.8\%. It outperforms ViPRA by 20.0 percentage points, UniVLA (all) by 1.8 points, PALM by 2.0 points, $\pi_{0.5}$ (full inputs) by 4.6 points, and $\pi_{0.5}$ (RGB--language) by 17.2 points.

These comparisons provide two complementary controls. ViPRA and RoVLA share the same video-pretrained VLM backbone, so their performance gap primarily reflects the effectiveness of the proposed post-training framework rather than differences in pretrained initialization. The comparison with $\pi_{0.5}$ (RGB--language) further removes the advantage of additional wrist-view or proprioceptive inputs. Together, the results show that RoVLA more effectively converts broad video-derived priors into target-robot control and maintains reliable continuous action generation over long-horizon manipulation tasks.

\begin{table}[t]
\centering
\footnotesize
\begin{tabular*}{\columnwidth}{@{\extracolsep{\fill}}lcc@{}}
\toprule
\textbf{Method} & \textbf{Action Modeling} & \textbf{Succ. (\%)} \\
\midrule
OpenVLA~\citeyearpar{kim24openvla}
    & Discrete tokens & 54.0 \\
$\pi_{0}$-FAST~\citeyearpar{black2024pi0}
    & Continuous flow & 60.0 \\
$\pi_{0}$~\citeyearpar{black2024pi0}
    & Continuous flow & 85.0 \\
UniVLA (human)~\citeyearpar{bu2025univla}
    & Continuous actions & 79.0 \\
UniVLA (all)~\citeyearpar{bu2025univla}
    & Continuous actions & 92.0 \\
ViPRA~\citeyearpar{routray2025vipra}
    & Continuous flow & 73.8 \\
$\pi_{0.5}$ (full inputs)~\citeyearpar{black2025pi05}
    & Continuous flow & 89.2 \\
$\pi_{0.5}$ (RGB--language)
    & Continuous flow & 76.6 \\
PALM~\citeyearpar{liu2026palm}
    & Continuous diffusion & 91.8 \\
\midrule
\textbf{RoVLA}
    & \textbf{Continuous flow} & \textbf{93.8} \\
\bottomrule
\end{tabular*}
\caption{Average success rates on LIBERO-10.}
\label{tab:sim_results}
\end{table}

\paragraph{Real-World Results.}
\label{sec:exp_real}

\begin{figure}[t]
\centering
\includegraphics[width=0.94\linewidth]{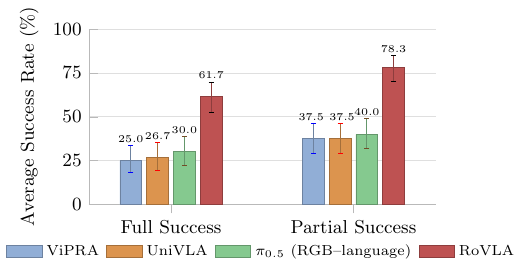}
\caption{Aggregate real-world full and cumulative partial success rates over 120 trials per method under the matched third-person RGB--language setting. Error bars denote two-sided 95\% Wilson score confidence intervals.}
\label{fig:real_task_bars}
\end{figure}

We next evaluate RoVLA under visual variation and multi-stage physical execution. As shown in Fig.~\ref{fig:real_task_bars}, RoVLA achieves 61.7\% full success and 78.3\% cumulative partial success across 120 trials. Among the input-matched baselines, $\pi_{0.5}$ (RGB--language) achieves 30.0\% full success and 40.0\% cumulative partial success. Relative to this baseline, RoVLA improves full and cumulative partial success by 31.7 and 38.3 percentage points, respectively.

Table~\ref{tab:real_results} reports the per-task results under both matched and native-input observation settings. Under the matched third-person RGB--language setting, RoVLA consistently outperforms ViPRA, UniVLA, and $\pi_{0.5}$ (RGB--language). It achieves the highest full-success rate on all four tasks, covering fine-grained placement, sequential object transfer, visually varied bowl stacking, and multi-stage drawer manipulation settings.

Moving from $\pi_{0.5}$ (RGB--language) to $\pi_{0.5}$ (full inputs) improves full success from 30.0\% to 42.5\% and cumulative partial success from 40.0\% to 65.0\%. This improvement confirms that the additional inputs provide useful information about local gripper--object geometry, contact state, and robot configuration. Nevertheless, RoVLA uses only third-person RGB observations and still exceeds $\pi_{0.5}$ (full inputs) by 19.2 percentage points in full success and 13.3 points in cumulative partial success. RoVLA achieves higher full success on every task and higher partial success on three of the four tasks, showing that its advantage cannot be attributed solely to differences in observation inputs.

\begin{table}[t]
\centering
\setlength{\tabcolsep}{1.2pt}
\begin{tabular*}{\columnwidth}{@{\extracolsep{\fill}}lccccc@{}}
\toprule
\multicolumn{6}{l}{\textit{Full Success (\%)}} \\
\midrule
\textbf{Task}
& \textbf{ViPRA}
& \textbf{UniVLA}
& \shortstack{\textbf{$\pi_{0.5}$}\\\textbf{RGB}}
& \shortstack{\textbf{$\pi_{0.5}$}\\\textbf{Full}}
& \textbf{RoVLA} \\
\midrule
Mug-to-plate
& 16.7 & 13.3 & 16.7 & 30.0 & \textbf{46.7} \\
Dual-mug basket
& 13.3 & 10.0 & 13.3 & 20.0 & \textbf{50.0} \\
Bowl stacking
& 60.0 & 46.7 & 43.3 & 66.7 & \textbf{83.3} \\
Drawer + close
& 10.0 & 36.7 & 46.7 & 53.3 & \textbf{66.7} \\
\midrule
\textbf{Average}
& 25.0 & 26.7 & 30.0 & 42.5 & \textbf{61.7} \\
\bottomrule

\addlinespace[2pt]
\toprule
\multicolumn{6}{l}{\textit{Cumulative Partial Success (\%)}} \\
\midrule
\textbf{Task}
& \textbf{ViPRA}
& \textbf{UniVLA}
& \shortstack{\textbf{$\pi_{0.5}$}\\\textbf{RGB}}
& \shortstack{\textbf{$\pi_{0.5}$}\\\textbf{Full}}
& \textbf{RoVLA} \\
\midrule
Mug-to-plate
& 33.3 & 23.3 & 23.3 & \textbf{53.3} & 50.0 \\
Dual-mug basket
& 16.7 & 13.3 & 16.7 & 43.3 & \textbf{86.7} \\
Bowl stacking
& 76.7 & 63.3 & 66.7 & 83.3 & \textbf{90.0} \\
Drawer + close
& 23.3 & 50.0 & 53.3 & 80.0 & \textbf{86.7} \\
\midrule
\textbf{Average}
& 37.5 & 37.5 & 40.0 & 65.0 & \textbf{78.3} \\
\bottomrule
\end{tabular*}
\caption{
Per-task real-world full and cumulative partial success rates
(\%, 30 trials per task).
All methods except $\pi_{0.5}$ (full inputs) use matched
third-person RGB observations and language instructions.
}
\label{tab:real_results}
\end{table}

The strong Bowl stacking result demonstrates robustness to changes in lighting, background, table surface, object layout, and distractors. The gains on Dual-mug basket and Drawer + close further indicate more reliable execution across successive action chunks. In particular, RoVLA improves cumulative partial success over $\pi_{0.5}$ (full inputs) by 43.3 points on Dual-mug basket, suggesting a substantial advantage in sequential object transfer.

The gap between full and cumulative partial success increases with task horizon. Mug-to-plate and Bowl stacking show relatively small gaps, indicating that successful initial interactions are usually followed by task completion. Dual-mug basket and Drawer + close exhibit larger gaps because they require additional object transfers or terminal drawer closure after reaching earlier subgoals.

\begin{figure}[t]
\centering
\includegraphics[width=\linewidth]{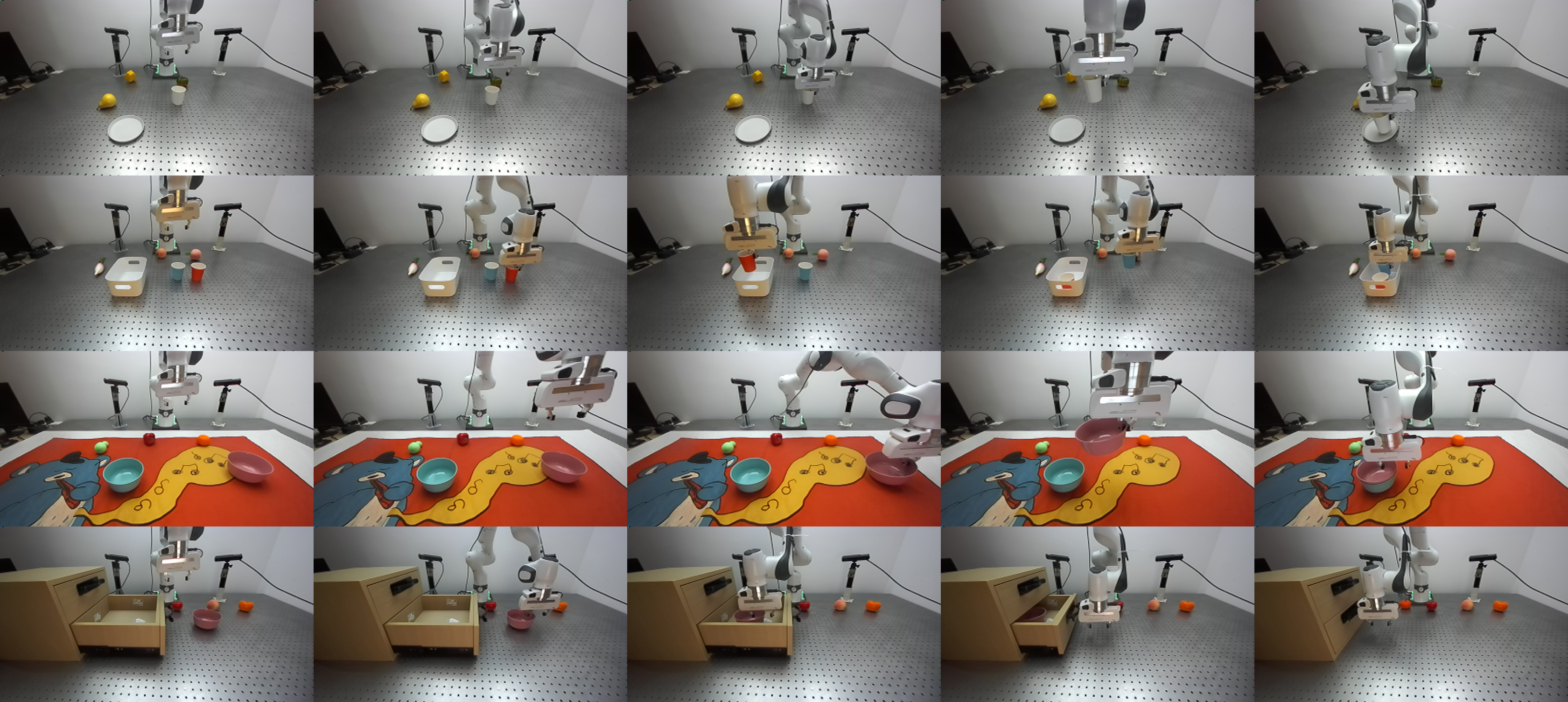}
\caption{Successful RoVLA executions on Mug-to-plate, Dual-mug basket, Bowl stacking, and Drawer + close, shown from top to bottom.}
\label{fig:real_qualitative}
\end{figure}

Fig.~\ref{fig:real_qualitative} shows successful RoVLA executions across the four tasks. Together, the quantitative and qualitative results demonstrate improved visual generalization and multi-stage closed-loop execution on the target robot.

\paragraph{Emergent Out-of-Demonstration Behaviors.}
RoVLA occasionally completes Dual-mug basket using strategies absent from the expert demonstrations, such as transporting both mugs together and selecting diverse grasp sides on open containers. ViPRA, despite sharing the same video-pretrained backbone, does not exhibit similar behaviors. The supplementary videos illustrate these emergent strategies and suggest that Ground-and-Align post-training better preserves and activates the broad interaction priors inherited from video pretraining.

\subsection{Ablation Studies}
\label{sec:ablation}

\paragraph{Complementary Contributions of EG and FPA.}
Table~\ref{tab:ablation} compares RoVLA with the shared video-pretrained foundation and two single-stage variants. \textit{+ EG} applies only Embodied Grounding, \textit{+ FPA} directly applies Flow Preference Alignment without EG, and RoVLA performs EG followed by FPA within the complete framework. In both ablation tables, \textit{Foundation} denotes the shared video-pretrained VLM prior to any EG or FPA post-training.

\begin{table}[t]
\centering
\small
\setlength{\tabcolsep}{3.5pt}
\begin{tabular*}{\linewidth}{@{\extracolsep{\fill}}lc@{}}
\toprule
\textbf{Variant} & \textbf{Succ. (\%)} \\
\midrule
Foundation & 73.8 \\
\quad + EG & 74.4 \\
\quad + FPA & 79.0 \\
\textbf{RoVLA} & \textbf{93.8} \\
\bottomrule
\end{tabular*}
\caption{Stage ablations on LIBERO-10. All variants start from the same video-pretrained VLM backbone.}
\label{tab:ablation}
\end{table}

The video-pretrained foundation achieves 73.8\% success, while \textit{+ EG} and \textit{+ FPA} reach 74.4\% and 79.0\%, respectively. RoVLA reaches 93.8\%, exceeding \textit{+ EG} by 19.4 points and \textit{+ FPA} by 14.8 points. These gaps show that neither target grounding nor flow alignment alone accounts for the performance of the complete framework. EG establishes target-specific observation--action correspondence while retaining broad robot-action supervision, whereas FPA further refines the grounded policy through relative expert-flow consistency. Together, the results support their complementary roles within the Ground-and-Align hierarchy.

\paragraph{Task-Specific Effects of EG and FPA.}
Table~\ref{tab:real_ablation} evaluates the same variants on Bowl stacking and Drawer + close, which emphasize visual variation and multi-stage execution, respectively. Each variant is evaluated over 30 trials per task.

\begin{table}[t]
\centering
\setlength{\tabcolsep}{2pt}
\begin{tabular*}{\linewidth}{@{\extracolsep{\fill}}lccc@{}}
\toprule
\textbf{Variant}
& \shortstack{\textbf{Bowl}\\\textbf{stacking}}
& \shortstack{\textbf{Drawer}\\\textbf{+ close}}
& \textbf{Average} \\
\midrule
Foundation & 60.0 & 10.0 & 35.0 \\
\quad + EG & 76.7 & 16.7 & 46.7 \\
\quad + FPA & 66.7 & 40.0 & 53.3 \\
\textbf{RoVLA} & \textbf{83.3} & \textbf{66.7} & \textbf{75.0} \\
\bottomrule
\end{tabular*}
\caption{Task-specific real-world full-success ablations (\%, 30 trials per task).}
\label{tab:real_ablation}
\end{table}

On visually varied Bowl stacking, \textit{+ EG} reaches 76.7\%, compared with 60.0\% for the foundation and 66.7\% for \textit{+ FPA}, supporting its role in target grounding and visual coverage. On the longer-horizon Drawer + close task, \textit{+ FPA} reaches 40.0\%, compared with 10.0\% for the foundation and 16.7\% for \textit{+ EG}, consistent with improved execution across successive action chunks. RoVLA performs best on both tasks at 83.3\% and 66.7\%, exceeding the stronger single-stage variant by two trials (6.7 points) and eight trials (26.7 points), respectively. The reversal between the two single-stage variants shows that neither stage dominates uniformly, while the complete framework benefits from both target grounding and closed-loop policy alignment.

\subsection{Failure Analysis}
\label{sec:failure_analysis}

Although RoVLA achieves the best overall performance, failures remain. The real-world tasks jointly require precise grasping and placement, robustness to visual variation, and stable execution across multiple stages. Analyzing these failure cases helps reveal the main limitations of existing models and provides guidance for future improvements.

ViPRA often reaches the intended object but remains vulnerable to inaccurate grasp alignment and unstable initial contact, causing later action chunks to operate outside the demonstrated state distribution. UniVLA captures task-relevant interaction structure through latent actions, but translating these abstractions into precise 7D control remains challenging under a single external view. Under the matched setting, $\pi_{0.5}$ (RGB--language) lacks wrist-view and proprioceptive information about local gripper--object geometry and contact states, making fine manipulation and long-horizon correction more difficult. Although $\pi_{0.5}$ (full inputs) improves both full and partial success, Table~\ref{tab:real_results} shows that it remains below RoVLA overall, indicating that the performance gap is not solely caused by input restrictions.

RoVLA substantially reduces these errors but does not eliminate them. Its remaining failures mainly occur during highly precise initial contact or final-stage completion after an otherwise correct rollout, such as narrow-target placement or terminal drawer closure. These cases reveal that the current framework does not explicitly estimate contact states, evaluate action feasibility, or model the downstream physical consequences of candidate flows, motivating future contact-aware, recovery-oriented, and foresight-aware policy alignment strategies for more robust long-horizon execution.

\FloatBarrier
\section{Conclusion and Limitations}
\label{sec:conclusion}

We introduced \textbf{RoVLA}, a hierarchical Ground-and-Align post-training framework for adapting a video-pretrained vision--language foundation to continuous target-robot control using limited demonstrations. Embodied Grounding grounds the inherited semantic and motion priors in the target embodiment and action space using broad robot data and domain-randomized target demonstrations, while Flow Preference Alignment refines the grounded flow policy through offline expert-consistency alignment with a reference constraint. Experiments in simulation and the real world demonstrate strong gains over competitive baselines.

\noindent \textbf{Limitations.}
A current limitation is that FPA evaluates flow hypotheses through local expert-flow agreement, without considering downstream state consequences. Consequently, locally consistent flows may still accumulate errors or reach unfavorable states during long-horizon execution. The objective also lacks action-feasibility assessment and recovery mechanisms for off-distribution deviations. Future work could develop foresight-aware alignment and extend RoVLA to mobile manipulation and bimanual control.

\section*{Acknowledgments}
This work was supported by the National Natural
Science Foundation of China (NSFC) under Grant
No. 62606500 and by the Natural Science Foundation
of Shandong Province under Grant No. 2026HWYQ-026.

\bibliography{references}

@article{osa2018imitation,
  title   = {An Algorithmic Perspective on Imitation Learning},
  author  = {Osa, Takayuki and Pajarinen, Joni and Neumann, Gerhard and Bagnell, J. Andrew and Abbeel, Pieter and Peters, Jan},
  journal = {Foundations and Trends in Robotics},
  volume  = {7},
  number  = {1--2},
  pages   = {1--179},
  year    = {2018}
}

@inproceedings{ross2011dagger,
  title     = {A Reduction of Imitation Learning and Structured Prediction to No-Regret Online Learning},
  author    = {Ross, St{\'e}phane and Gordon, Geoffrey and Bagnell, J. Andrew},
  booktitle = {Proceedings of the 14th International Conference on Artificial Intelligence and Statistics},
  pages     = {627--635},
  year      = {2011}
}

@article{brohan2022rt1,
  title   = {{RT-1}: Robotics Transformer for Real-World Control at Scale},
  author  = {Brohan, Anthony and Brown, Noah and Carbajal, Justice and Chebotar, Yevgen and Dabis, Joseph and Finn, Chelsea and others},
  journal = {arXiv preprint arXiv:2212.06817},
  year    = {2022}
}

@inproceedings{driess2023palme,
  title     = {{PaLM-E}: An Embodied Multimodal Language Model},
  author    = {Driess, Danny and Xia, Fei and Sajjadi, Mehdi S. M. and Lynch, Corey and Chowdhery, Aakanksha and Ichter, Brian and Wahid, Ayzaan and Tompson, Jonathan and Vuong, Quan and Yu, Tianhe and Huang, Wenlong and Chebotar, Yevgen and Sermanet, Pierre and Duckworth, Daniel and Levine, Sergey and Vanhoucke, Vincent and Hausman, Karol and Toussaint, Marc and Greff, Klaus and Zeng, Andy and Mordatch, Igor and Florence, Pete},
  booktitle = {Proceedings of the 40th International Conference on Machine Learning},
  series    = {Proceedings of Machine Learning Research},
  volume    = {202},
  pages     = {8469--8488},
  year      = {2023}
}

@inproceedings{zitkovich2023rt2,
  title     = {{RT-2}: Vision-Language-Action Models Transfer Web Knowledge to Robotic Control},
  author    = {Zitkovich, Brianna and Vuong, Quan and Vanhoucke, Vincent and others},
  booktitle = {Conference on Robot Learning},
  year      = {2023}
}

@article{oxe2023openx,
  title   = {Open X-Embodiment: Robotic Learning Datasets and {RT-X} Models},
  author  = {Open X-Embodiment Collaboration and O'Neill, Abby and Gupta, Abhinav and others},
  journal = {arXiv preprint arXiv:2310.08864},
  year    = {2023}
}

@article{ghosh2024octo,
  title   = {Octo: An Open-Source Generalist Robot Policy},
  author  = {{Octo Model Team} and Ghosh, Dibya and Walke, Homer and Pertsch, Karl and Black, Kevin and Mees, Oier and Dasari, Sudeep and Hejna, Joey and Kreiman, Tobias and Xu, Charles and Luo, Jianlan and Tan, You Liang and Chen, Lawrence Yunliang and Sanketi, Pannag and Vuong, Quan and Xiao, Ted and Sadigh, Dorsa and Finn, Chelsea and Levine, Sergey},
  journal = {arXiv preprint arXiv:2405.12213},
  year    = {2024}
}

@article{kim24openvla,
  title   = {OpenVLA: An Open-Source Vision-Language-Action Model},
  author  = {Kim, Moo Jin and Pertsch, Karl and Karamcheti, Siddharth and Xiao, Ted and Balakrishna, Ashwin and Nair, Suraj and Rafailov, Rafael and Foster, Ethan and Lam, Grace and Sanketi, Pannag and Vuong, Quan and Kollar, Thomas and Burchfiel, Benjamin and Tedrake, Russ and Sadigh, Dorsa and Levine, Sergey and Liang, Percy and Finn, Chelsea},
  journal = {arXiv preprint arXiv:2406.09246},
  year    = {2024}
}

@article{black2024pi0,
  title   = {{$\pi_0$}: A Vision-Language-Action Flow Model for General Robot Control},
  author  = {Black, Kevin and Brown, Noah and Driess, Danny and Esmail, Adnan and Equi, Michael and Finn, Chelsea and Fusai, Niccolo and Groom, Lachy and Hausman, Karol and Ichter, Brian and Jakubczak, Szymon and Jones, Tim and Ke, Liyiming and Levine, Sergey and Li-Bell, Adrian and Mothukuri, Mohith and Nair, Suraj and Pertsch, Karl and Shi, Lucy Xiaoyang and Tanner, James and Vuong, Quan and Walling, Anna and Wang, Haohuan and Zhilinsky, Ury},
  journal = {arXiv preprint arXiv:2410.24164},
  year    = {2024}
}

@article{black2025pi05,
  title   = {{$\pi_{0.5}$}: a Vision-Language-Action Model with Open-World Generalization},
  author  = {{Physical Intelligence} and Black, Kevin and Brown, Noah and Darpinian, James and Dhabalia, Karan and Driess, Danny and Esmail, Adnan and Equi, Michael and Finn, Chelsea and Fusai, Niccolo and Galliker, Manuel Y. and Ghosh, Dibya and Groom, Lachy and Hausman, Karol and Ichter, Brian and Jakubczak, Szymon and Jones, Tim and Ke, Liyiming and LeBlanc, Devin and Levine, Sergey and Li-Bell, Adrian and Mothukuri, Mohith and Nair, Suraj and Pertsch, Karl and Ren, Allen Z. and Shi, Lucy Xiaoyang and Smith, Laura and Springenberg, Jost Tobias and Stachowicz, Kyle and Tanner, James and Vuong, Quan and Walke, Homer and Walling, Anna and Wang, Haohuan and Yu, Lili and Zhilinsky, Ury},
  journal = {arXiv preprint arXiv:2504.16054},
  year    = {2025}
}

@article{routray2025vipra,
  title   = {ViPRA: Video Prediction for Robot Actions},
  author  = {Routray, Sandeep and Pan, Hengkai and Jain, Unnat and Bahl, Shikhar and Pathak, Deepak},
  journal = {arXiv preprint arXiv:2511.07732},
  year    = {2025}
}

@inproceedings{chi2023diffusionpolicy,
  title     = {Diffusion Policy: Visuomotor Policy Learning via Action Diffusion},
  author    = {Chi, Cheng and Xu, Zhenjia and Feng, Siyuan and Cousineau, Eric and Du, Yilun and Burchfiel, Benjamin and Tedrake, Russ and Song, Shuran},
  booktitle = {Robotics: Science and Systems},
  year      = {2023}
}

@article{zhao2023act,
  title   = {Learning Fine-Grained Bimanual Manipulation with Low-Cost Hardware},
  author  = {Zhao, Tony Z. and Kumar, Vikash and Levine, Sergey and Finn, Chelsea},
  journal = {arXiv preprint arXiv:2304.13705},
  year    = {2023}
}

@inproceedings{nair2023r3m,
  title     = {{R3M}: A Universal Visual Representation for Robot Manipulation},
  author    = {Nair, Suraj and Rajeswaran, Aravind and Kumar, Vikash and Finn, Chelsea and Gupta, Abhinav},
  booktitle = {Proceedings of the 6th Conference on Robot Learning},
  series    = {Proceedings of Machine Learning Research},
  volume    = {205},
  pages     = {892--909},
  year      = {2023}
}

@article{xiao2022mvp,
  title   = {Masked Visual Pre-training for Motor Control},
  author  = {Xiao, Tete and Radosavovic, Ilija and Darrell, Trevor and Malik, Jitendra},
  journal = {arXiv preprint arXiv:2203.06173},
  year    = {2022}
}

@inproceedings{walke2023bridgedatav2,
  title     = {{BridgeData V2}: A Dataset for Robot Learning at Scale},
  author    = {Walke, Homer Rich and Black, Kevin and Zhao, Tony Z. and Vuong, Quan and Zheng, Chongyi and Hansen-Estruch, Philippe and He, Andre Wang and Myers, Vivek and Kim, Moo Jin and Du, Max and Lee, Abraham and Fang, Kuan and Finn, Chelsea and Levine, Sergey},
  booktitle = {Proceedings of the 7th Conference on Robot Learning},
  series    = {Proceedings of Machine Learning Research},
  volume    = {229},
  pages     = {1723--1736},
  year      = {2023}
}

@article{liu2023libero,
  title   = {LIBERO: Benchmarking Knowledge Transfer for Lifelong Robot Learning},
  author  = {Liu, Bo and Zhu, Yifeng and Gao, Chongkai and Feng, Yihao and Liu, Qiang and Zhu, Yuke and Stone, Peter},
  journal = {Advances in Neural Information Processing Systems},
  year    = {2023}
}

@inproceedings{tobin2017domainrand,
  title     = {Domain Randomization for Transferring Deep Neural Networks from Simulation to the Real World},
  author    = {Tobin, Joshua and Fong, Rachel and Ray, Alex and Schneider, Jonas and Zaremba, Wojciech and Abbeel, Pieter},
  booktitle = {2017 IEEE/RSJ International Conference on Intelligent Robots and Systems},
  pages     = {23--30},
  year      = {2017}
}

@inproceedings{sadeghi2017cad2rl,
  title     = {{CAD}$^2${RL}: Real Single-Image Flight without a Single Real Image},
  author    = {Sadeghi, Fereshteh and Levine, Sergey},
  booktitle = {Robotics: Science and Systems},
  year      = {2017}
}

@inproceedings{james2019rcan,
  title     = {Sim-to-Real via Sim-to-Sim: Data-Efficient Robotic Grasping via Randomized-to-Canonical Adaptation Networks},
  author    = {James, Stephen and Wohlhart, Paul and Kalakrishnan, Mrinal and Kalashnikov, Dmitry and Irpan, Alex and Ibarz, Julian and Levine, Sergey and Hadsell, Raia and Bousmalis, Konstantinos},
  booktitle = {Proceedings of the IEEE/CVF Conference on Computer Vision and Pattern Recognition},
  pages     = {12627--12637},
  year      = {2019}
}

@inproceedings{fujimoto2019bcq,
  title     = {Off-Policy Deep Reinforcement Learning without Exploration},
  author    = {Fujimoto, Scott and Meger, David and Precup, Doina},
  booktitle = {Proceedings of the 36th International Conference on Machine Learning},
  series    = {Proceedings of Machine Learning Research},
  volume    = {97},
  pages     = {2052--2062},
  year      = {2019}
}

@inproceedings{kumar2020cql,
  title     = {Conservative {Q}-Learning for Offline Reinforcement Learning},
  author    = {Kumar, Aviral and Zhou, Aurick and Tucker, George and Levine, Sergey},
  booktitle = {Advances in Neural Information Processing Systems},
  year      = {2020}
}

@inproceedings{kostrikov2022iql,
  title     = {Offline Reinforcement Learning with Implicit {Q}-Learning},
  author    = {Kostrikov, Ilya and Nair, Ashvin and Levine, Sergey},
  booktitle = {International Conference on Learning Representations},
  year      = {2022}
}

@inproceedings{chen2021decisiontransformer,
  title     = {Decision Transformer: Reinforcement Learning via Sequence Modeling},
  author    = {Chen, Lili and Lu, Kevin and Rajeswaran, Aravind and Lee, Kimin and Grover, Aditya and Laskin, Michael and Abbeel, Pieter and Srinivas, Aravind and Mordatch, Igor},
  booktitle = {Advances in Neural Information Processing Systems},
  year      = {2021}
}

@article{mandlekar2022whatmatters,
  title   = {What Matters in Learning from Offline Human Demonstrations for Robot Manipulation},
  author  = {Mandlekar, Ajay and Xu, Danfei and Wong, Josiah and Nasiriany, Soroush and Wang, Chen and Kulkarni, Rohun and others},
  journal = {Proceedings of Machine Learning Research},
  volume  = {164},
  pages   = {3413--3445},
  year    = {2022}
}

@article{ye2024lapa,
  title   = {Latent Action Pretraining from Videos},
  author  = {Ye, Seonghyeon and Jang, Joel and Jeon, Byeongguk and Joo, Sejune and Yang, Jianwei and Peng, Baolin and Mandlekar, Ajay and Tan, Reuben and Chao, Yu-Wei and Lin, Bill Yuchen and Liden, Lars and Lee, Kimin and Gao, Jianfeng and Zettlemoyer, Luke and Fox, Dieter and Seo, Minjoon},
  journal = {arXiv preprint arXiv:2410.11758},
  year    = {2024}
}

@article{pai2025mimicvideo,
  title   = {mimic-video: Video-Action Models for Generalizable Robot Control Beyond VLAs},
  author  = {Pai, Jonas and Achenbach, Liam and Montesinos, Victoriano and Forrai, Benedek and Mees, Oier and Nava, Elvis},
  journal = {arXiv preprint arXiv:2512.15692},
  year    = {2025}
}

@article{collins2025amplify,
  title   = {AMPLIFY: Actionless Motion Priors for Robot Learning from Videos},
  author  = {Collins, Jeremy A. and Cheng, Lor{\'a}nd and Aneja, Kunal and Wilcox, Albert and Joffe, Benjamin and Garg, Animesh},
  journal = {arXiv preprint arXiv:2506.14198},
  year    = {2025}
}

@article{chen2026pirl,
  title   = {{$\pi$RL}: Online RL Fine-tuning for Flow-based Vision-Language-Action Models},
  author  = {Chen, Kang and Liu, Zhihao and Zhang, Tonghe and Guo, Zhen and Xu, Si and Lin, Hao and others},
  journal = {arXiv preprint arXiv:2510.25889},
  year    = {2026}
}

@article{lyu2025fpo,
  title   = {Reinforcement Fine-Tuning of Flow-Matching Policies for Vision-Language-Action Models},
  author  = {Lyu, Mingyang and Sun, Yinqian and Lin, Erliang and Li, Huangrui and Chen, Ruolin and Zhao, Feifei and Zeng, Yi},
  journal = {arXiv preprint arXiv:2510.09976},
  year    = {2025}
}

@article{liang2025videopolicy,
  title   = {Video Generators are Robot Policies},
  author  = {Liang, Junbang and Tokmakov, Pavel and Liu, Ruoshi and Sudhakar, Sruthi and Shah, Paarth and Ambrus, Rares and Vondrick, Carl},
  journal = {arXiv preprint arXiv:2508.00795},
  year    = {2025}
}

@article{chen2025largevideoplanner,
  title   = {Large Video Planner Enables Generalizable Robot Control},
  author  = {Chen, Boyuan and Zhang, Tianyuan and Geng, Haoran and Song, Kiwhan and Zhang, Caiyi and Li, Peihao and Freeman, William T. and Malik, Jitendra and Abbeel, Pieter and Tedrake, Russ and Sitzmann, Vincent and Du, Yilun},
  journal = {arXiv preprint arXiv:2512.15840},
  year    = {2025}
}

@article{bu2025univla,
  title   = {UniVLA: Learning to Act Anywhere with Task-centric Latent Actions},
  author  = {Qingwen Bu and Yanting Yang and Jisong Cai and Shenyuan Gao and Guanghui Ren and Maoqing Yao and Ping Luo and Hongyang Li},
  journal = {arXiv preprint arXiv:2505.06111},
  year    = {2025}
}

@article{liu2026palm,
  title   = {PALM: Progress-Aware Policy Learning via Affordance Reasoning for Long-Horizon Robotic Manipulation},
  author  = {Liu, Yuanzhe and Zhu, Jingyuan and Mo, Yuchen and Li, Gen and Cao, Xu and Jin, Jin and Shen, Yifan and Li, Zhengyuan and Yu, Tianjiao and Yuan, Wenzhen and Ding, Fangqiang and Lourentzou, Ismini},
  journal = {arXiv preprint arXiv:2601.07060},
  year    = {2026}
}

@inproceedings{bharadhwaj2024track2act,
  title     = {{Track2Act}: Predicting Point Tracks from Internet Videos Enables Generalizable Robot Manipulation},
  author    = {Bharadhwaj, Homanga and Mottaghi, Roozbeh and Gupta, Abhinav and Tulsiani, Shubham},
  booktitle = {European Conference on Computer Vision},
  pages     = {306--324},
  year      = {2024}
}

@inproceedings{chen2025moto,
  title     = {{Moto}: Latent Motion Token as the Bridging Language for Learning Robot Manipulation from Videos},
  author    = {Chen, Yi and Ge, Yuying and Tang, Weiliang and Li, Yizhuo and Ge, Yixiao and Ding, Mingyu and Shan, Ying and Liu, Xihui},
  booktitle = {Proceedings of the IEEE/CVF International Conference on Computer Vision},
  pages     = {19752--19763},
  year      = {2025}
}

@inproceedings{yang2026como,
  title     = {{CoMo}: Learning Continuous Latent Motion from Internet Videos for Scalable Robot Learning},
  author    = {Yang, Jiange and Shi, Yansong and Zhu, Haoyi and Liu, Mingyu and Ma, Kaijing and Wang, Yating and Wu, Gangshan and He, Tong and Wang, Limin},
  booktitle = {Proceedings of the IEEE/CVF Conference on Computer Vision and Pattern Recognition},
  pages     = {42352--42363},
  year      = {2026}
}

@inproceedings{song2026fmsteer,
  title     = {{FM-Steer}: Enhance Generalist Policies with Value-Guided Cascaded Denoising},
  author    = {Song, Haoming and Qu, Delin and Yao, Yuanqi and Chen, Qizhi and Li, Jiarui and Lv, Qi and Tang, Yiwen and Kang, Li and Zhou, Heng and Gao, Xianqiang and Tang, Yuhang and Li, Xiaofan and Shi, Modi and Ren, Guanghui and Yao, Maoqing and Zhao, Bin and Wang, Dong and Li, Xuelong},
  booktitle = {Proceedings of the IEEE/CVF Conference on Computer Vision and Pattern Recognition},
  pages     = {13407--13418},
  year      = {2026}
}

@inproceedings{ma2026vita,
  title     = {Unifying Perception and Action: A Hybrid-Modality Pipeline with Implicit Visual Chain-of-Thought for Robotic Action Generation},
  author    = {Ma, Xiangkai and Xing, Lekai and Zhang, Han and Li, Wenzhong and Lu, Sanglu},
  booktitle = {Proceedings of the IEEE/CVF Conference on Computer Vision and Pattern Recognition},
  pages     = {22380--22390},
  year      = {2026}
}

@inproceedings{liang2026mmact,
  title     = {{MM-ACT}: Learn from Multimodal Parallel Generation to Act},
  author    = {Liang, Haotian and Chen, Xinyi and Wang, Bin and Chen, Mingkang and Liu, Yitian and Zhang, Yuhao and Chen, Zanxin and Yang, Tianshuo and Chen, Yilun and Pang, Jiangmiao and Liu, Dong and Yang, Xiaokang and Mu, Yao and Shao, Wenqi and Luo, Ping},
  booktitle = {Proceedings of the IEEE/CVF Conference on Computer Vision and Pattern Recognition},
  pages     = {35080--35090},
  year      = {2026}
}

@inproceedings{xiao2026avavla,
  title     = {{AVA-VLA}: Improving Vision-Language-Action Models with Active Visual Attention},
  author    = {Xiao, Lei and Li, Jifeng and Gao, Juntao and Ye, Feiyang and Jin, Yan and Qian, Jingjing and Zhang, Jing and Wu, Yong and Yu, Xiaoyuan},
  booktitle = {Proceedings of the IEEE/CVF Conference on Computer Vision and Pattern Recognition},
  pages     = {13453--13463},
  year      = {2026}
}

@inproceedings{zhang2026atomicvla,
  title     = {{AtomicVLA}: Unlocking the Potential of Atomic Skill Learning in Robots},
  author    = {Zhang, Likui and Tang, Tao and Zhan, Zhihao and Chen, Xiuwei and Chen, Zisheng and Han, Jianhua and Zhu, Jiangtong and Xu, Pei and Xu, Hang and Wu, Hefeng and Lin, Liang and Liang, Xiaodan},
  booktitle = {Proceedings of the IEEE/CVF Conference on Computer Vision and Pattern Recognition},
  pages     = {20743--20754},
  year      = {2026}
}

@inproceedings{li2026vlageneralization,
  title     = {{VLA} Models Are More Generalizable Than You Think: Revisiting Physical and Spatial Modeling},
  author    = {Li, Weiqi and Zhang, Quande and Zhai, Ruifeng and Lin, Liang and Wang, Guangrun},
  booktitle = {Proceedings of the IEEE/CVF Conference on Computer Vision and Pattern Recognition},
  pages     = {35025--35035},
  year      = {2026}
}

@inproceedings{zhang2026foreact,
  title     = {{ForeAct}: Steering Your {VLA} with Efficient Visual Foresight Planning},
  author    = {Zhang, Zhuoyang and Yang, Shang and Hu, Qinghao and Huang, Luke J. and Hou, James and Sun, Yufei and Lu, Yao and Han, Song},
  booktitle = {Proceedings of the IEEE/CVF Conference on Computer Vision and Pattern Recognition},
  pages     = {37195--37205},
  year      = {2026}
}

@inproceedings{wang2023informative,
  title     = {Informative Data Mining for One-shot Cross-Domain Semantic Segmentation},
  author    = {Wang, Yuxi and Liang, Jian and Xiao, Jun and Mei, Shuqi and Yang, Yuran and Zhang, Zhaoxiang},
  booktitle = {Proceedings of the IEEE/CVF International Conference on Computer Vision},
  pages     = {1064--1074},
  year      = {2023},
  doi       = {10.1109/ICCV51070.2023.00104}
}

@article{wang2023mmt,
  title   = {{MMT}: Cross Domain Few-Shot Learning via Meta-Memory Transfer},
  author  = {Wang, Wenjian and Duan, Lijuan and Wang, Yuxi and Fan, Junsong and Zhang, Zhaoxiang},
  journal = {IEEE Transactions on Pattern Analysis and Machine Intelligence},
  volume  = {45},
  number  = {12},
  pages   = {15018--15035},
  year    = {2023},
  doi     = {10.1109/TPAMI.2023.3306352}
}

@inproceedings{zhou2025scenex,
  title     = {{SceneX}: Procedural Controllable Large-Scale Scene Generation},
  author    = {Zhou, Mengqi and Wang, Yuxi and Hou, Jun and Zhang, Shougao and Li, Yiwei and Luo, Chuanchen and Peng, Junran and Zhang, Zhaoxiang},
  booktitle = {Proceedings of the AAAI Conference on Artificial Intelligence},
  volume    = {39},
  number    = {10},
  pages     = {10806--10814},
  year      = {2025},
  doi       = {10.1609/aaai.v39i10.33174}
}

\end{document}